\ifdefined\XeTeXversion
  \RequirePackage[OT1]{fontenc}
  \PassOptionsToClass{nofonttune}{IEEEtran}
\else
  \RequirePackage[T1]{fontenc}
\fi
\documentclass[journal]{IEEEtran}
\ifdefined\XeTeXversion
  \usepackage[no-math]{fontspec}
\fi
\usepackage{amsmath,amssymb,booktabs,graphicx}
\ifdefined\XeTeXversion
  \DeclareFontFamily{U}{msb}{}
  \DeclareFontShape{U}{msb}{m}{n}{<->msbm10}{}
  \DeclareFontShape{OML}{cmm}{m}{it}{<-6>cmmi5<6-7>cmmi6<7-8>cmmi7<8-10>cmmi9<10->cmmi10}{}
  \DeclareFontShape{OMS}{cmsy}{m}{n}{<-7>cmsy6<7-8>cmsy7<8-10>cmsy9<10->cmsy10}{}
  \DeclareFontShape{OT1}{cmr}{m}{n}{<-6>cmr5<6-7>cmr6<7-8>cmr7<8-10>cmr9<10->cmr10}{}
\fi

\newcommand{\paperinfo}{%
  /Title (Component Replacement in Transfer Learning Systems Under Joint Regret and Loss Criteria)
  /Author (Tyler Cody and Peter Beling)
  /Subject (Preprint, revision R5)}
\ifdefined\XeTeXversion
  \AtBeginDvi{}
\else
  \ifdefined
  \fi
\fi
\newtheorem{theorem}{Theorem}
\newtheorem{proposition}[theorem]{Proposition}
\newtheorem{corollary}[theorem]{Corollary}

\newcommand{\M}{\mathcal M}
\newcommand{\C}{\mathcal C}
\newcommand{\PP}{\mathcal P}
\newcommand{\QQ}{\mathcal Q}
\newcommand{\R}{\mathbb R}

\newcommand{\CP}{\operatorname{Comp}}

\begin{document}
\title{Component Replacement in Transfer Learning Systems Under Joint Regret and Loss Criteria}
\author{Tyler~Cody and Peter~Beling%
\thanks{Both authors are with the School of Data Science, University of Virginia, Charlottesville, VA, USA.}}

\markboth{Preprint R5 \quad $\cdot$ \quad Transfer learning and systems engineering}{Cody and Beling: Component Replacement in Transfer Learning Systems}
\maketitle
\raggedbottom
\begin{abstract}
When a learning component is replaced, an operator may require the new system to match a chosen balance of regret and loss or to preserve every attainable tradeoff. Which source histories must remain available to demonstrate failure? We study finite deterministic systems in which the operator observes the surviving library before choosing a policy. Consider $n\ge2$ possible worlds, at most $s$ original observation cells and a stable fit supported by at most $r$ histories. If every nonempty sublibrary is admissible, the stronger requirement admits the smaller worst-case witness. The sharp bounds are $r+s+2n-1$ for a regret-first selection and $r+s+n$ for all tradeoffs. Selecting one point can require additional histories to establish its continued optimality. When only the observation partition coarsens, the difference between the sharp bounds is one for $2\le s\le n$. Under Lipschitz dependence on a shared mean, the full comparison admits an inverse-size approximation in fixed dimension, while reference selection can be discontinuous. We give exact tests and check them by exhaustive enumeration. In one simulated production line, refitting after two withdrawals raises the required allowance from 2.589 to 10.402 units, reversing approval at five units.
\end{abstract}

\section{Introduction}
\IEEEPARstart{W}{hich} histories must an engineer retain to demonstrate that a proposed learning component cannot replace the current one? Consider a detector that uses a two-bit estimate of an operating regime. A proposed component transmits one bit. The decoder uses the estimate to select a model from an earlier installation or decline transfer. The receiver also uses the numerical estimate to fit the detector. Coarsening the signal can merge regimes that previously called for different decisions. It can also change the cost of the same decision in the same regime.

An interface test can establish that the receiver accepts the signal. A production engineer also needs to know whether the line can meet its output requirement. This distinction motivates a systems theory of artificial intelligence \cite{motivate} and arises in open architectures for learning systems \cite{open}. We use the relational description of abstract systems theory \cite{ast} to ask which operating choices survive a change of component.

The operator must approve the change before knowing which source records will be available at the next installation. Once that library is known, the operator refits the surviving histories and commits to an observation plan and a rule for choosing a source. The target regime remains hidden. A record that no deployed policy selects can still affect performance through the joint fit or through the benchmark against which decisions are evaluated.

Earlier work on transfer learning characterizes the structure and behavior of source and target systems \cite{perspective} and asks which targets a given source can serve \cite{alst}. Suppose every target has a suitable source. If two targets produce the same observation, the decoder must choose the same source for both or decline transfer for both. A replacement can therefore leave every source--target prediction intact and still prevent the operator from meeting a requirement. Section~\ref{sec:worked} gives a three-target example.

We measure a policy by its worst loss and its worst regret over possible target regimes. In each regime the informed benchmark may choose both the plan and the action with advance knowledge of that regime. It uses the same library, fit and options as the system under evaluation. A replacement can lower regret simply by worsening its own informed benchmark. We therefore require one policy to meet both limits.

An operator with fixed priorities may wish to preserve the point that minimizes worst regret and, among ties, worst loss. An operator anticipating a change of priorities may instead require a response to every attainable original tradeoff. Each tradeoff may elicit a different response. We call a library witnessing a violation of the specified allowance a \emph{failure witness}.

The stronger requirement can take fewer histories to falsify in the worst case. To see why, delete a history that made a competing policy look poor in one world. The competitor may now win on regret despite a higher absolute loss. The selected reference has changed. Yet the former winner remains available, so it can still demonstrate that a tradeoff was lost.

We quantify this distinction for $n\ge2$ worlds and at most $s$ distinguishable observations under any original plan. For each library, suppose one set of at most $r$ histories preserves both systems' partitions and all surviving and permanent cost columns in \emph{every} nonempty sublibrary containing that set. When all nonempty libraries are legal, Theorem~\ref{thm:size} gives sharp bounds of $r+s+2n-1$ and $r+s+n$ for the selected and full comparisons. These counts bound the size of a library attaining the largest violation. A search may still inspect exponentially many libraries.

Theorem~\ref{thm:pure} isolates the effect of lost information. If only the partition coarsens, the two sharp bounds become $r+s+n$ and $r+s+n-1$ for $s\ge2$. Theorem~\ref{thm:approx} treats a shared mean, for which a small exact support may not exist. Full coverage then admits a uniform approximation under regularity conditions that still allow the selected reference to change abruptly. We check the calculations by enumeration and test the detector on new targets.

\section{Background and Related Work}\label{sec:background}
\subsection{The system boundary and the engineering question}
Dori et al.\ \cite{dori} identify seven worldviews in their study of how engineers and scientists define a system. Their synthesis emphasizes the behavior or meaning that emerges when parts are arranged together. We take a formal minimalist view. The detector can be the system under study in a calibration test and a component in a production study. Its false alarm rate has the same definition in both. The cost of an alarm in lost shipments depends on the station's position and the contents of adjacent buffers.

In the abstract systems theory of Mesarovic and Takahara \cite{ast,gst}, a system is a relation on a family of sets. Designating inputs and outputs gives a relation $S_{\rm io}\subseteq X\times Y$. When two components share a signal $z$, their external relation can be written by requiring the existence of a common value of $z$ and then projecting it out. For replacement, we need to know which inputs yield the \emph{same} $z$. A decoder observing only $z$ must take the same action on all such inputs for a fixed plan and library.

Wymore's mathematical treatment of systems engineering \cite{wymore67,wymore93} connects models of system behavior and coupling to requirements on inputs, outputs, performance, tradeoffs and tests. In these terms, the two-bit and one-bit estimates describe alternative designs. A limit on production shortfall specifies performance. The choice between preserving one operating point and preserving all attainable tradeoffs determines which tests can establish compliance.

\subsection{Simulation and hazard analysis}
Two engineering methods illustrate how a choice of system description shapes the evidence an engineer can obtain. The Discrete Event System Specification (DEVS) formalism describes the dynamics of individual models and the coupling of their inputs and outputs \cite{devs}. \"Oren and Zeigler \cite{oren} trace the influence of Wymore's work on these foundations. Wach, Zeigler and Salado \cite{wach} relate DEVS explicitly to Wymore's design framework. In manufacturing, Ruiz-Martin and Wainer \cite{devsline} use DEVS to study bottlenecks and work in progress. A model of this kind can connect the timing of a detector alarm to the number of units shipped.

System-Theoretic Process Analysis (STPA) draws on the System-Theoretic Accident Model and Processes (STAMP). It examines the control structure, the feedback available to controllers and the circumstances in which a control action or its omission can lead to a hazard \cite{stpa}. SAE J3307 specifies analysis activities and deliverables across industries \cite{saestpa}. For example, a NASA study used STPA to examine interactions in the energy storage and electric powertrain of an aircraft concept \cite{nasastpa}. For a learning component, an analogous question is whether its signal hides a distinction that the controller needs to act in time.

\subsection{Abstract learning systems and transfer}
Mesarovician abstract learning systems theory \cite{mals} describes learning at successive levels of detail. At the input--output level a deterministic learner maps data $d$ and an input $x$ to an output $y$. At the cascade level induction produces $\theta=A(d)$ and a hypothesis map gives $y=h_\theta(x)$. Exposing $\theta$ specifies what another component can reuse. The goal-seeking level specifies the objective and search that produce $\theta$.

The systems theory of transfer learning \cite[Def.~8]{alst} lets the target algorithm receive source knowledge along with target data. Work on homomorphisms between learning systems \cite{homo} relates multi-task learning to parallel connections and meta-learning to cascades. The transfer and meta-learning process algebra \cite{process} distinguishes changing the knowledge supplied to a fixed induction rule from changing the rule itself. Its MeTTa implementation represents learning systems and operators in typed spaces \cite{metta}. An operation can be well typed and still leave the receiver unable to meet its performance requirement.

In \eqref{eq:interface} a source $a$ supplies its fitted parameter $u_a$. The induction rule $A$ stays fixed as the available target data, signal $z$ and parameter $u_a$ vary. A withdrawal can change $u_a$ even when $a$ survives. The operator evaluates the policy across regimes and may have a different objective from the one used to fit the learner.

Consider a machine rebuild. Empirical transfer distance can help an engineer assess whether a prognostic model will remain useful after the rebuild \cite{distance}. The effect of degraded monitoring on line throughput depends on how the machine interacts with other stations \cite{faults}. Negative transfer can also propagate between connected learners \cite{cascade}. Earlier manufacturing studies traced recovery of line output after transfer \cite{factory1,factory2}. Here the operator must compare two architectures before knowing which maintenance histories will remain available.

\subsection{Which behavior must a replacement preserve?}
Systems theory provides several notions of approximation. Girard and Pappas \cite{girard} quantify how closely one system can reproduce the behavior of another through approximate simulation and related relations. Here two systems may have quite different trajectories yet give the operator the same attainable performance. We compare policies through two aggregate costs. Our composition statement consequently concerns substitutions evaluated in common operating contexts. It does not imply behavioral simulation.

Statistical analyses of representation transfer relate the performance on new tasks to the diversity of the training tasks \cite{trip}. Negative transfer is commonly assessed against learning without source data \cite{wang}. We include that alternative as an action available after observing the learned state. Because the state itself may have changed, declining transfer need not restore the original system's performance. The alternative also enters the informed benchmark.

\subsection{What information is sufficient for a decision?}
Blackwell's comparison of experiments \cite{blackwell0} asks whether an information structure supports decisions at least as good as another across decision problems. Restricted comparisons can bound the number of actions relevant to a test \cite{blackwell}. Value-based distances instead ask how much optimized values can differ across games \cite{value}. We restrict the tests to responses realizable by the receiver on its available records. We also allow the transmitted value to enter the cost directly. Coarsening the observation partition alone does not describe this operation.

The selectable acts and those used to compute regret can belong to different menus \cite{regret}. In learning under distribution shift, Agarwal and Zhang \cite{agarwal} compare a predictor with the best predictor separately for each distribution. We similarly form an informed comparison in each possible world. Here a source withdrawal changes the menu of admissible responses for two systems and may change the cost of each remaining response. A comparison based on fixed pairwise losses would omit the latter effect.

\subsection{From attainable sets to realizable source libraries}
Ning and You \cite{ning} optimize worst cost and minimax regret together in robust planning. For fixed attainable sets our two comparisons are the additive epsilon indicator \cite{epsilon} applied to a singleton and to a full reference set. The full comparison is also a directed set scalarization in the sense of Ha \cite{ha}. We use the corresponding triangle inequality and the reference-point scalarization of Pascoletti and Serafini \cite{ps}. Our task is to determine which trained histories must coexist to witness these inequalities when the attainable sets themselves are induced by those histories.

Stable sample compression \cite{stable} studies when a retained sample reproduces a learned output. Margellos, Prandini and Lygeros \cite[Lemma~3]{scenario} combine compression sets for two optimization problems in cascade. In our problem a record also supplies a selectable action and may determine an informed minimum. Even after compression preserves the fit, deleting that record can change the optimal policy. Section~\ref{sec:size} counts the additional labels needed for each specification. Section~\ref{sec:mean} adapts the rounding argument of Ambrus, B\'ar\'any and Grinberg \cite[Sec.~2]{sums} to retain these labels when the fit is a mean.

The natural test for whether an added record raises the gap can also fail the locality axiom of violator spaces \cite[Def.~6]{violator}. Take two worlds, one plan, full revelation under $P$ and no information under $Q$. Both have the same fixed loss columns $c=(2,2)$, $a=(0,1)$ and $b=(1,0)$. On $\{c\}$, $\{c,a\}$ and $\{c,b\}$, a common action attains both informed minima. Both gaps are zero. On $\{c,a,b\}$ the informed vector is $(0,0)$ and the best blind action incurs one unit of regret. Adding $a$ to $\{c\}$ leaves the value unchanged but makes $b$ a value-raising addition. This rules out the direct identification of violators with such additions.

\section{Learning Interfaces and Joint Replacement}\label{sec:model}
\begin{figure}[t]
\centering\includegraphics[width=\columnwidth]{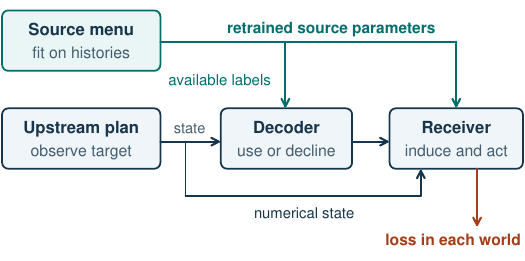}
\caption{A transfer continuation. The decoder sees the learned state and selects a history or declines transfer. The same numerical state can enter induction directly. Removing a history may change the fit of every other history.}
\label{fig:interface}
\end{figure}
\subsection{Information available to the decision maker}
Let $K$ be a bank of $m$ labelled source histories and $\M$ a nonempty family of nonempty subsets. The menu $M\in\M$ is observed before planning. A joint induction rule fits the surviving histories. The system then commits to an upstream plan and decoder. A hidden world $w\in W$, $|W|=n$, specifies the target and its observation trajectory. Plans, actions and worlds range over finite nonempty sets. Policies are deterministic.

Each original plan $p\in\PP$ induces an observed state $z^P_{pw}$ whose equality classes form a partition $\C_p$ of $W$. Write $s$ for the maximum number of original cells across menus and plans. The decoder chooses one action per cell from $S=M\cup D_0$. The disjoint set $D_0$ contains permanent actions, possibly none. In particular, a target-only action may consume the learned state and later target data without consulting any history. It participates in decisions and informed benchmarks, contributes no training record and cannot be withdrawn. Replacement $Q$ uses the same labels with plans $q\in\QQ$ and its own partitions.

The fit and the partitions can depend on $M$. We suppress this dependence in fixed-menu formulas. For source record $D_a$, shared fit $h=H(M)$ and permitted target data $D_w^{\rm obs}$, one realization is
\begin{equation}\label{eq:interface}
 \begin{gathered}
 u_a=J_a(D_a,h),\qquad \theta=A(D_w^{\rm obs},z^P_{pw},u_a),\\
 F_{pwa}=c_{pw}+\ell_w(\theta).
 \end{gathered}
\end{equation}
Declining transfer can supply a null source argument. The receiver $A$ is fixed across architectures. Costs may include acquisition, subsequent updates and operation. The corresponding table for $Q$ is $G$. Validation inputs that identify a world may arrive only after selection.

We call a change \emph{pure observation coarsening} when the plan sets agree and, for every menu and plan, each $Q$ cell is a union of $P$ cells and $G_{pwa}=F_{pwa}$ for all available actions, including permanent ones. The signal then affects decisions only through the decoder. A refit can still change the shared tables across menus. In Fig.~\ref{fig:interface}, direct use of the numerical state by the receiver permits more general substitutions.

\subsection{The operator's requirements}
For a policy $\pi=(p,d)$ let $F_\pi(w)=F_{pw\,d(C_p(w))}$, where $C_p(w)$ contains $w$. Define
\begin{equation}
 f_w(a)=\min_p F_{pwa}, \qquad m_P(w)=\min_{a\in S} f_w(a).
\end{equation}
\begin{equation}
 \begin{aligned}
 R_P(\pi)&=\max_w[F_\pi(w)-m_P(w)],\\
 L_P(\pi)&=\max_w F_\pi(w).
 \end{aligned}
\end{equation}

The informed benchmark sees $w$ before choosing both plan and action under the same fit. Write $g_w,m_Q,R_Q,L_Q$ for the corresponding quantities on $Q$. Let $E_X$ be the set of attainable $(R_X,L_X)$ pairs for $X=P,Q$. Absolute loss means loss before subtracting any benchmark.

The original operating point $(V_P,B_P)$ is the lexicographic minimum of $E_P$, minimizing regret first. Put
\begin{align}
 J_M&=\min_{(r,l)\in E_Q}\max\{r-V_P,l-B_P\},\label{eq:J}\\
 D_M&=\max_{(t,b)\in E_P}\min_{(r,l)\in E_Q}
                     \max\{r-t,l-b\}.\label{eq:D}
\end{align}
Write $J=\max_{M\in\M}J_M$ and $D=\max_{M\in\M}D_M$. Both are signed, with $J_M\le D_M$ and $J\le D$. A tolerance $\epsilon$ covers the selected reference exactly when $J\le\epsilon$. Requiring $D\le\epsilon$ permits a different response to each original tradeoff. Each response must satisfy both coordinates. Only Pareto-efficient pairs are needed. The policies may adapt to the observed menu. The response in \eqref{eq:J} need not minimize regret on $Q$.

With $\theta(y)=\max_i y_i$, \eqref{eq:D} equals Ha's $h^\ell(E_Q,E_P)$ \cite[Sec.~4]{ha}. In the notation of the additive indicator \cite{epsilon}, \eqref{eq:J} replaces $E_P$ by the singleton $\{(V_P,B_P)\}$.

\subsection{A decision requiring one policy}\label{sec:single}
Suppose a maintenance action uses a transferred model or a local model. The entries below are losses in units of unfilled demand. The original sensor distinguishes two cells, the replacement only one.
\[
\begin{array}{c|cc|cc}
 w & P\text{ code} & Q\text{ code}&\text{Transfer}&\text{Local}\\\hline
 1&A&U&0&2\\
 2&B&U&4&3\\
 3&A&U&1&0
\end{array}
\]
Both informed vectors are $(0,3,0)$. Using transfer on $A$ and declining on $B$ yields $(R,L)=(1,3)$, the best original pair. The replacement can always transfer, giving $(1,4)$, or always decline, giving $(2,3)$. Each separate optimum matches the corresponding original coordinate. No single policy attains $(1,3)$ and $J_M=D_M=1$. This is a constructed example, independent of the simulation in Section~\ref{sec:plant}.

\subsection{When the choice of reference changes the decision}\label{sec:worked}
A second example separates the two specifications. Let the possible targets be $0,11,12$ with squared prediction error. Under one plan, $P$ distinguishes the third target from the first two and $Q$ sees a single cell. Source statistics are 1 and 17. The receiver predicts $(b_a+\mu_M)/2$ when given source $a$ with statistic $b_a$, where $\mu_M$ is the mean of surviving statistics. Declining transfer gives the fixed prediction 7. This is pure observation coarsening.

With both records, $\mu_M=9$ and the predictions are 5, 7 and 13. Both informed vectors are $(25,4,1)$. On the first cell only predictions 5 and 7 can contribute efficient pairs for $P$. Choosing 13 on the second cell gives the following two efficient points. The only efficient blind response predicts 7 throughout.
\[
\begin{array}{c|c|c|c}
 &\text{Predictions}&\text{Losses}&(R,L)\\\hline
 P&(7,7,13)&(49,16,1)&(24,49)\\
 P&(5,5,13)&(25,36,1)&(32,36)\\
 Q&(7,7,7)&(49,16,25)&(24,49)
\end{array}
\]
The blind response matches the selected point exactly. An operator willing to accept eight more units of regret can reduce the original worst loss from 49 to 36. The replacement cannot deliver that reduction. Thus $J_M=0$ and $D_M=13$.

With only one source, refitting returns its own statistic. The shared efficient point is $(48,49)$ with source 1 and $(0,49)$ with source 17. Table~\ref{tab:worked} compares this refit with two other ways to supply the same receiver. Freezing the mean at 9 leaves prediction 5 available when only source 1 survives. Then $P$ can predict $(5,5,7)$ with pair $(20,36)$, whereas the best blind pair is $(24,49)$. That singleton alone now defeats the selected specification.
\begin{table}[t]
\centering\footnotesize
\caption{Gaps $(J_M,D_M)$ by surviving source statistics. The last column maximizes each gap over all three menus.}\label{tab:worked}
\setlength{\tabcolsep}{3.5pt}
\begin{tabular}{lcccc}
\toprule
Source prediction & $\{1\}$ & $\{17\}$ & $\{1,17\}$ & $(J,D)$\\
\midrule
$b_a$ & $(0,0)$ & $(0,0)$ & $(0,0)$ & $(0,0)$\\
$(b_a+\mu_M)/2$ & $(0,0)$ & $(0,0)$ & $(0,13)$ & $(0,13)$\\
$(b_a+9)/2$ & $(13,13)$ & $(12,12)$ & $(0,13)$ & $(13,13)$\\
\bottomrule
\end{tabular}
\end{table}

For any allowance from zero up to but excluding 13, both specifications pass under independent fitting, only the selected specification passes under refitting and neither passes under the frozen mean.

\subsection{A cap on the informed benchmark}
To compare against $(t,b)$, observe that
\[
 \max\{r-t,l-b\}=\max\{r,l-(b-t)\}-t.
\]
It suffices to vary a scalar $\lambda=b-t$. Define
\begin{equation}
 T_X(\lambda)=\min_{(r,l)\in E_X}\max\{r,l-\lambda\}.
 \label{eq:T}
\end{equation}
This is a Pascoletti--Serafini scalarization \cite{ps} with reference $(0,\lambda)$ and direction $(1,1)$. It is continuous, piecewise linear and nonincreasing with slopes in $\{-1,0\}$ wherever differentiable. Its final plateau is $V_X$ and begins at $\eta_X=B_X-V_X$. Indeed, attaining $V_X$ requires a regret minimizer with loss at most $\lambda+V_X$.

There is an equivalent decision-theoretic interpretation \cite[p.~5]{regret}. Treat each complete policy as an act. Add a constant-cost act $\lambda$ to the benchmark menu alone. In each world any plan and action can be extended to a complete policy, so the new informed cost is $\min\{m_X(w),\lambda\}$. The feasible policies are unchanged. This observation gives the following cellwise test.

\begin{theorem}[Joint replacement]\label{thm:cap}
At each menu,
\begin{align}
 T_Q(\lambda)&=\min_q\max_{C\in\C_q}\min_{a\in S}
   \max_{w\in C}\big[G_{qwa}-\min\{m_Q(w),\lambda\}\big],\label{eq:cell}\\
 J_M&=T_Q(\eta_P)-T_P(\eta_P),\label{eq:single}\\
 D_M&=\max_{\lambda\in\R}\big[T_Q(\lambda)-T_P(\lambda)\big].\label{eq:all}
\end{align}
In \eqref{eq:all} it suffices to try the caps $b-t$ from original attainable pairs $(t,b)$. The cell formula also applies to $P$.
\end{theorem}
\begin{IEEEproof}
For any policy, taking the larger of its regret and its loss minus $\lambda$ subtracts the smaller of the informed cost and $\lambda$ in each world. The decoder's feasible set is a Cartesian product across cells for a fixed plan. Selecting the best action in each cell simultaneously attains the best worst value for that plan. This proves \eqref{eq:cell}.

Against $(t,b)$, the optimal slack is $T_Q(b-t)-t$. For the selected reference $T_P(\eta_P)=V_P$. For any pair $T_P(b-t)\le t$, so its slack is no larger than the difference at $b-t$. Conversely take a pair attaining $T_P(\lambda)$ and a replacement pair covering it within $D_M$. Both coordinates increase by at most $D_M$, hence $T_Q(\lambda)\le T_P(\lambda)+D_M$. These inequalities prove equality and attainment.
\end{IEEEproof}

For a cap above every informed cost, $T_X=V_X$, recovering the regret-only comparison. Below every informed cost, $T_X$ equals the minimum worst absolute loss minus the cap. Both endpoint differences lower-bound $D_M$. For $J_M$ the separate bounds are $V_Q-V_P$ and $\min_\gamma L_Q(\gamma)-B_P$. For unequal tolerances $e_R,e_L$ against $(t,b)$, test
\[
 T_Q(b+e_L-t-e_R)\le t+e_R.
\]
To generate the original nondominated pairs, sweep regret bounds $t$ over the differences $F_{pwa}-m_P(w)$. Within each plan and cell retain only actions of regret at most $t$. Minimize the largest raw cost in each cell, take the worst cell, then the best feasible plan. Every efficient pair is recovered because its regret is attained in some world. This avoids enumerating complete decoders.

\begin{figure}[t]
\centering\includegraphics[width=\columnwidth]{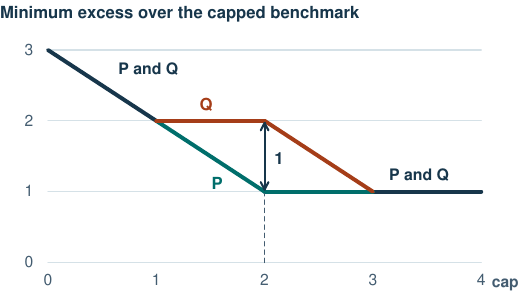}
\caption{The transfer-or-local decision of Section~\ref{sec:single}. The curves $T_P$ and $T_Q$ agree for low and high caps. Testing the raw loss and regret separately inspects only those ends. At the original plateau onset $\eta_P=2$, a single replacement policy needs one extra unit.}
\label{fig:curves}
\end{figure}
Figure~\ref{fig:curves} shows the two capped curves for the transfer-or-local example of Section~\ref{sec:single}. Their endpoint differences vanish, but at $\eta_P=2$ they differ by one.

The option to decline transfer has no general monotonic effect on the gap. Let $P$ reveal the world and $Q$ be blind, with identical loss columns and one plan each. Starting with $(1,1)$ gives zero gap. Adding a permanent $(0,2)$ improves the first informed loss and raises $J_M$ to one. Conversely, starting with $(1,0)$ and $(0,1)$ gives gap one, which drops to zero with a permanent $(0,0)$. The interpretation of declining must therefore include its effect on the informed alternatives.

\subsection{Sequential substitutions}
\begin{corollary}[Composition]\label{cor:compose}
For three architectures evaluated on the same family of menus and continuations,
\[
 D(P,R)\le D(P,Q)+D(Q,R).
\]
The corresponding statement for $J$ can fail even when both intermediate allowances are zero.
\end{corollary}
\begin{IEEEproof}
The first statement specializes the directed triangle inequality in \cite[Prop.~4.5]{ha}. In our representation the differences in \eqref{eq:all} telescope at each menu and cap. Maximizing their sum proves the inequality. For the second assertion use one fixed menu with two sources, two worlds, one blind plan per system, and the same permanent action $(0,16)$. The two source columns are
\[
\begin{array}{c|cc|c}
 &1&2&(V,B)\\ \hline
 P&(10,9)&(3,8)&(3,8)\\
 Q&(1,9)&(3,8)&(1,9)\\
 R&(1,9)&(10,8)&(1,9).
\end{array}
\]
Interpret the two columns as competing maintenance histories and the permanent action as local operation. The common informed vector is $(0,8)$. The middle system matches the first pair but selects a different operating point as its own reference. The last matches that selected pair. Thus $J(P,Q)=J(Q,R)=0$ while $J(P,R)=1$. Here $D(Q,R)=1$. The last system cannot retain the middle system's lower-loss point $(3,8)$ without extra regret.
\end{IEEEproof}

This is a law for replacing components in a common class of contexts. It requires that the middle system's attainable pairs are the same in both comparisons. If a downstream component is also changed, the tested contexts must include the states made reachable by the earlier substitution. Nothing in the inequality establishes closure under arbitrary feedback.

\section{Certificates Under Coupled Induction}\label{sec:cert}
To certify failure we must identify records that can coexist under an admissible fit. Assume $h$ suffices to reconstruct the two sets of partitions and costs on all retained actions. Within each class $\M_h$ these are fixed tables restricted to the available labels. We suppress $h$ in fixed-menu formulas. It may collect multiple fits or identify a whole menu. The latter choice gives no computational advantage. Any cover by fixed-table families suffices.

For example, let the source statistics be $0,1,3$ and fix a class with two records and mean $1/2$. Requiring the zero record and permitting all three forces selection of the first two. If the record with value 1 is forbidden, there is no completion, although the required set is contained in the permitted set.

\subsection{Certifying a lower bound}
A change of library affects the feasible decoder, the informed alternatives and possibly the fitted columns. Within a fixed-table class define $\CP_h(I,U)$ to return an admissible $M\in\M_h$ with $I\subseteq M\subseteq U$ or report failure. We call such an $M$ a completion. In every test below a required action in $D_0$ is already present, and every permission test must pass on $D_0$. Only history labels enter the query.

Choose an original policy $\pi$, thresholds $t,b$ with $L_P(\pi)\le b$, and a cell $Z_q$ for every replacement plan. For each world choose a replacement comparator label $y_w$ or use only the raw loss bound. Define
\begin{align}
 c_w&=\begin{cases}
 \min\{t+g_w(y_w),b\},&\text{label chosen},\\
 b,&\text{otherwise},
 \end{cases}\\
 A_\pi(a)&=\max_w[F_\pi(w)-f_w(a)],\\
 H_Z(a)&=\min_q\max_{w\in Z_q}[G_{qwa}-c_w].
\end{align}
Require the actions of $\pi$ and all chosen labels $y_w$. Permit exactly actions $a$ with $A_\pi(a)\le t$ and $H_Z(a)\ge j$. The following two additional rules distinguish the selected reference from full coverage.

\begin{enumerate}
\item \emph{Regret alone suffices.} Require a label $y_w$ in every world and $t+g_w(y_w)\le b$ for all $w$.
\item \emph{Protect original optimality.} Require original comparator labels $x_w$ for all worlds. Choose a cell $C_p$ for every original plan. Impose the additional permission test
\begin{equation}
 \min_p\max_{w\in C_p}[F_{pwa}-f_w(x_w)]\ge t .
 \label{eq:protect}
\end{equation}
\end{enumerate}

\begin{theorem}[Completion]\label{thm:completion}
For any real $j$, $D\ge j$ if and only if the basic test has a completion for some choices in some class. Likewise $J\ge j$ if and only if the basic test with either additional rule has a completion. Required history labels give $I$ and permitted histories give $U$. Every successful completion witnesses the respective inequality.
\end{theorem}
\begin{IEEEproof}
In a completion, the original policy has regret at most $t$ against every comparator and loss at most $b$. The chosen labels give $\min\{t+m_Q(w),b\}\le c_w$. For every $q$, any action on $Z_q$ incurs $G_{qwa}-c_w\ge j$ in at least one world. Thus no replacement response to $\pi$ can have slack below $j$. This proves the lower bound for $D$.

Under the first rule the same cells force $V_Q\ge t+j$ while $V_P\le t$. Hence $J_M\ge j$. Under the second rule \eqref{eq:protect} forces every original plan to have regret at least $t$. Therefore $V_P=t$ and $\pi$ is eligible for the tie-break, giving $B_P\le b$. The replacement cells now force $J_M\ge j$.

Conversely take a qualifying menu, an original reference attaining the relevant comparison, and its actual pair $(t,b)$. Choose worldwise informed replacement labels where $t+m_Q(w)<b$, and use $b$ elsewhere. For each $q$ a worst cell in \eqref{eq:cell} gives the required $Z_q$. This proves necessity for $D$. For $J$, if $t+m_Q(w)\le b$ everywhere, supply all informed labels and use rule 1. Otherwise choose original informed labels and a worst regret cell of each original plan. These give rule 2. In every case the starting menu completes the requirements.
\end{IEEEproof}

When every nonempty menu in an interval is legal and shares the same fitted tables, the deletion procedure in the Appendix can eliminate explicit replacement comparator choices. In general the completion query is essential.

\subsection{An upper certificate for search}
For the selected-reference test, simply exchanging $P$ and $Q$ does not reverse the benchmark. A separate certificate can eliminate a whole family of menus whose values do not exceed one already evaluated.

\begin{proposition}\label{prop:reverse}
At a seed menu let $t=V_P$, $b=B_P$, $j=J_M$. Retain a regret-optimal original policy $\pi$, a joint-optimal replacement policy $\gamma$ and original informed labels $x_w$. For each $p$ choose cells $C_p,E_p$ as specified below. Permit $a$ only if \eqref{eq:protect} holds and
\begin{align}
 A_\pi(a)&\le t,\quad
 \max_w[G_\gamma(w)-g_w(a)]\le t+j,\label{eq:guard}\\
 \forall p\ \exists w\in E_p:\ 
 F_{pwa}&>f_w(x_w)+t\ \text{or}\  F_{pwa}\ge b.
 \label{eq:tie}
\end{align}
There are choices containing the seed in this interval. Every completion has $J_{M'}\le j$.
\end{proposition}
\begin{IEEEproof}
Take a worst regret cell $C_p$ in each original plan. Because no plan attains regret at most $t$ and loss strictly below $b$, every plan has a cell $E_p$ in which every available action violates at least one of those requirements. Otherwise cellwise choices would assemble a better policy. Thus the seed meets all tests. In every completion the regret bounds force $V_P'=t$. The retained original comparators and \eqref{eq:tie} then exclude $B_P'<b$. The retained $\gamma$ has unchanged loss at most $b+j$ and regret at most $t+j$ by \eqref{eq:guard}. This gives the claimed upper bound.
\end{IEEEproof}

The inequality for regret in \eqref{eq:tie} must be strict. An action attaining exactly $t$ remains eligible when testing for an improvement in absolute loss. The two cells for a plan need not be the same.

\subsection{Procedure and computational requirements}
Start each class with its initial required and allowed sets. Use a stack of intervals.
\begin{enumerate}
\item Pop an interval and ask for a completion. Skip an empty interval. Otherwise evaluate its returned menu using \eqref{eq:cell} and update the incumbent.
\item Intersect the interval with the upper certificate of Proposition~\ref{prop:reverse}. Discard the intersection.
\item For each new required or forbidden label in turn, push the branch violating this condition while satisfying all preceding ones. Continue with the satisfying branch.
\end{enumerate}
These branches partition the complement by the first violated condition. The discarded intersection contains the seed and cannot improve its score. Each successful step removes at least one feasible menu. Encode a menu as a binary mask with bit $i$ marking history $i$. Returning the lowest mask at each query also preserves the lowest global maximizing mask. If the optimum exceeds the allowance, a forward certificate identifies a failing library and its blocking cells.

The reverse procedure may use exponentially many queries. The forward theorem gives a different complexity statement. In a fixed class $t$ is a difference of two original entries, $b$ an original entry and an extremal $j$ a replacement loss minus either $b$ or the sum of $t$ and a replacement informed entry. Thus only polynomially many scalar candidates arise. There are at most $(m+|D_0|)^s$ decoders per original plan and at most $(m+|D_0|+1)^{2n}$ comparator choices. The remaining cell choices are bounded for fixed $n$ and numbers of plans. Assume exact comparisons with polynomial bit costs. Under these fixed dimensions, polynomially many classes with polynomial table construction and completion give a polynomial threshold procedure. The exponent limits its practical appeal.

For example, if the fit uses the mean of integer statistics $b_a$ of magnitude at most $B_0$, condition on count and sum. There are at most $(m+1)(2mB_0+1)$ classes. Subtract the required labels' count and sum and run an include-or-exclude recurrence on the optional histories. For each reachable pair $(k,z)$ a new history also makes $(k+1,z+b_a)$ reachable. Keeping the smallest mask for each pair implements exact completion. This is pseudo-polynomial in the magnitudes. The permanent action never enters the count.

\subsection{Bounding all tradeoffs on an interval}
Full coverage admits a different way to discard menus. Write $T_X(A,B;\lambda)$ for \eqref{eq:cell} with selectable histories $A$ and informed comparison histories $B$. Include $D_0$ in both, assuming the smaller augmented set is nonempty. Within a fixed-table interval $I\subseteq M\subseteq U$ define
\[
 \mathcal B(I,U)=\max_\lambda
 [T_Q(I,U;\lambda)-T_P(U,I;\lambda)] .
\]
The mixed arguments are computational relaxations. They need not be realizable fits. Then
\begin{equation}
 \mathcal B(U,I)\ \le\ D_M\ \le\ \mathcal B(I,U).
 \label{eq:relax}
\end{equation}
Indeed expanding the selectable set cannot increase $T_X$, while expanding its reference set cannot decrease $T_X$. Apply these inequalities at a common cap before maximizing. The relaxed calculation uses the same finite sweep as Theorem~\ref{thm:cap}, including when a relaxed regret is negative.

Both bounds are exact at $I=U=M$. Starting at a seed, release one mandatory history or admit one additional history at a time whenever the new upper bound is at most the seed value. When $D_0$ is empty, keep at least one mandatory history. Discard the final interval and use the same first-violation partition. No step requires enumerating complete decoders. This argument uses the freedom to compare at a common cap. In \eqref{eq:single} the reference cap itself can move after every deletion, which is why the selected-reference search explicitly protects original optimality.

\section{How Many Histories Can a Failure Require?}\label{sec:size}

Fix a menu $M$. A \emph{stable support} is a set $H_M\subseteq M$ such that for every nonempty $M'$ with $H_M\subseteq M'\subseteq M$, both architectures have the same partitions as at $M$, and their fitted columns agree with those at $M$ on $M'\cup D_0$. The same support must work for every plan and world, including actions the chosen policy never uses. Independent per-record fitting with fixed observations permits $H_M=\varnothing$. If the only shared statistic is the midrange, one record at each extreme suffices.

\begin{theorem}[Sharp support bounds]\label{thm:size}
Suppose all nonempty libraries are legal, $n\ge2$, and each menu has stable support of size at most $r$. Some maximizing menus for the selected and full comparisons respectively satisfy
\begin{align}
 |M_J|&\le r+s+2n-1, &
 |M_D|&\le r+s+n.\label{eq:sizes}
\end{align}
Both bounds are attainable for every $1\le s\le n$ and $r\ge0$ in the finite model with a permanent action. With a minimum library size $k_0$ as the only further restriction, take the maximum of $k_0$ and each upper bound.
\end{theorem}
\begin{IEEEproof}

Start with a maximizing menu for each comparison. Retain its support and the at most $s$ histories selected by a witnessing original decoder. Permanent actions are present automatically. For $D$, also retain one informed action of $Q$ per world. The original policy remains available, its loss is fixed and its regret can only decrease as alternatives disappear. The replacement retains its informed minima but can only lose responses. Its required slack against that original policy cannot decrease, even if another original policy now dominates the witness.

For $J$, write $(t,b)=(V_P,B_P)$ at the maximizing menu. If $t+m_Q(w)\le b$ everywhere, the excess against this point is $V_Q-t$. Retaining one informed $Q$ action per world keeps $V_Q$ from decreasing, while the surviving original policy keeps the new $V_P$ at most $t$. This is rule 1 of Theorem~\ref{thm:completion}.

Otherwise retain an informed $P$ action in each world. All surviving original policies keep their regret and loss, so the original optimum and its tie-break survive. For $Q$ retain an informed action only in worlds with $t+m_Q(w)<b$. Elsewhere the raw bound $b$ still binds because deleting actions cannot lower $m_Q(w)$. At most $n-1$ replacement labels are needed. This is rule 2, with at most $n+(n-1)$ comparator histories.

The resulting sublibrary still maximizes the comparison. If needed, pad it from the initial menu to ensure nonemptiness or the specified minimum size. Every intermediate subset containing the retained labels preserves the argument. The next two constructions prove sharpness.
\end{IEEEproof}

\subsection{An instance requiring every label for the selected reference}
First take $r=0$. Use $s$ distinct labels $\alpha_j$, $n$ labels $\gamma_i$ and $n-1$ labels $\delta_i$, plus a permanent decline action. The following plans are blind except for one original plan using a partition into $s$ nonempty cells. Each unspecified action, including decline, receives the stated default cost.

Put $\beta_1=2$ and $\beta_i=4$ for $i>1$. In cell $j$ the distinguished plan costs 9 for $\alpha_j$ and 20 otherwise. For each world $i$ add original plans $Y_i,Z_i$.
\begin{itemize}
\item $Y_i$ costs 10 at $i$ and $4+\beta_w$ elsewhere.
\item $Z_i$ costs 20 outside $i$. At $i$ it costs 4 for $\gamma_i$ and $4+\beta_i$ otherwise.
\end{itemize}
The full original informed vector is 4, with $(V_P,B_P)=(5,9)$. Losing any $\alpha_j$ forces $B_P'\ge10$. If some $\gamma_i$ is lost while another survives, $Y_i$ has regret at most four while the distinguished plan has regret at least five. If all $\gamma_i$ are lost, $Y_2$ has regret two while the distinguished plan has at least three. Again $B_P'\ge10$.

Call worlds $1,\ldots,n-1$ low. The replacement has the following plans.
\begin{itemize}
\item A default plan costs 2 in low worlds and 19 in world $n$.
\item For each low $i$, a plan costs 15 at $i$, 2 at other low worlds and 16 at $n$.
\item For each low $i$, another plan costs 2 in low worlds except that $\delta_i$ gives zero at $i$. It costs 20 at $n$.
\end{itemize}
With all labels the informed vector is zero in low worlds and 16 at $n$. The joint excess is 10. If any original label is lost, the replacement default plan gives excess at most nine. If original labels remain but $\delta_i$ is missing, the plan costing 15 at $i$ gives excess at most eight. Thus all $s+2n-1$ histories are necessary.

\subsection{An instance attaining the full-comparison bound}
Use $s$ labels $\alpha_j$, $n$ labels $\delta_i$, and a permanent action. In each original cell $j$ charge 20 for $\alpha_j$ and 40 otherwise. Add a blind plan per world costing 20 there and 40 elsewhere. All original informed costs are 20. Every original pair is $(t,20+t)$ and the best $t$ is zero if every $\alpha_j$ is present and 20 otherwise.

For each $i$ give $Q$ two blind plans. One costs 10 there and one elsewhere. The other costs 11 elsewhere and one at $i$, reduced to zero by $\delta_i$. All replacement losses are at most 11, so only regret binds against every original pair. With every $\delta_i$ present $V_Q=10$. If $\delta_i$ is missing the first plan for $i$ gives regret at most nine. Only the complete menu realizes $D_M=10$.

For either construction adjoin $r$ records with default costs. Let the fit record whether all $r$ are present. If any is missing, set all \emph{history} columns to zero, leaving the permanent action unchanged. Then both architectures attain $(0,0)$ on every nonempty such menu. A complete fit has the $r$ added records as support, and an incomplete fit has empty support. Thus all $r$ additional records are necessary.

A single receiver can realize these tables. The state encodes a plan identifier and cell, and $u_a$ carries the history label and fit indicator. The receiver returns a vector of predicted costs, of which $\ell_w$ scores entry $w$. It need not know the world. A null source argument selects the permanent column. The constructions allow arbitrary plan-specific costs and a fit that tests the presence of designated records. They establish worst cases for the finite model.

\subsection{Isolating the effect of lost information}\label{sec:pure}
Under pure observation coarsening, knowing the world removes the only difference between the architectures. The two benchmarks can use the same informed plan and action. Write $m(w)$ for their common cost at a given menu.

\begin{theorem}[Pure observation coarsening]\label{thm:pure}
Under the hypotheses of Theorem~\ref{thm:size} with all nonempty libraries legal, suppose the substitution is a pure observation coarsening. If $2\le s\le n$, some maximizing menus satisfy
\begin{equation}\label{eq:pure}
 |M_J|\le r+s+n,\qquad |M_D|\le r+s+n-1 .
\end{equation}
Both bounds are sharp for every such $s,n$ and $r\ge0$ with a permanent action. For $s=1$ both gaps vanish.
\end{theorem}
\begin{IEEEproof}
Retain a stable support and a witnessing original decoder as before. For $J$, a single informed minimizer per world protects the regrets of surviving policies on both sides. With the selected original policy still available, its pair is unchanged and the response set can only shrink.

For $D$, let the original witness have pair $(t,b)$. The slack of a replacement policy $\gamma$ at these thresholds is
\[
 \max_w\bigl[G_\gamma(w)-\min\{t+m(w),b\}\bigr].
\]
Retain an informed minimizer only where $t+m(w)<b$. In every other world the cap remains $b$ after deletion. At a world $w_*$ attaining the original loss $b$, the inequality $t\ge b-m(w_*)$ excludes $w_*$ from the strict set. Hence at most $n-1$ comparators suffice. All surviving responses keep their old slack at the old thresholds. The original witness keeps loss $b$ and its regret can only fall. This proves the second bound. In either argument retain one arbitrary history if the set would be empty. When $s=1$ the partitions and costs coincide.

\emph{Sharpness for $J$.} First set $r=0$. Call worlds $i<n$ low and world $n$ high. Partition the worlds into $s$ nonempty cells, each with its own history $\alpha_j$. Add a distinct history $\gamma_i$ per world and a permanent action. The cost tables and plans below are common to both systems. Under two plans $A,B$, $P$ sees the partition and $Q$ is blind. In cell $j$ only $\alpha_j$ avoids a cost of 40. Its costs are
\[
\begin{array}{c|cc}
 &\text{Low}&\text{High}\\\hline
 A&5&9\\
 B&4&10
\end{array}
\]
Both systems are blind under the remaining plans.
\begin{itemize}
\item A default plan costs 2 in low worlds and 19 in the high world, for every action.
\item For each low $i$, plan $U_i$ costs 15 at $i$, 2 at other low worlds and 16 at $n$, for every action.
\item For each world $i$, plan $O_i$ costs 40 elsewhere. At a low $i$ it costs 0 for $\gamma_i$ and 2 otherwise. At $i=n$ it costs 4 for $\gamma_n$ and 9 otherwise.
\end{itemize}
Thus low informed costs are 0 or 2 and the high cost is 4 or 9 according to the presence of the respective $\gamma_i$. Any policy incurring 40 has regret at least 31 and is dominated by the default. Since $s\ge2$, a blind decoder on $A$ or $B$ always incurs 40 somewhere.

On the complete menu, $P$'s correct cell choices give $(5,9)$ on $A$ and $(6,10)$ on $B$. The default and each $U_i$ give $(15,19)$ and $(15,16)$, respectively. Thus $J_M=10$. If an $\alpha_j$ is absent, the efficient sets coincide. With all $\alpha_j$ but no $\gamma_n$, plan $B$ wins on regret with loss 10. Indeed, its regret is 4 if any low $\gamma_i$ survives and 2 otherwise, one less than that of $A$. The default gives slack 9. Finally, with all $\alpha_j$ and $\gamma_n$ but a missing low $\gamma_i$, $A$ still gives $(5,9)$ and $U_i$ gives $(13,16)$, so slack is at most 8. All $s+n$ labels are necessary.

\emph{Sharpness for $D$.} Omit $\gamma_n$ and fix the cost of $O_n$ at 4 in world $n$ for every action. When all $\alpha_j$ survive, $(5,9)$ dominates every other original pair. Thus $D_M=J_M$ and the preceding low-world calculation applies. When an $\alpha_j$ is missing, both systems have the same frontier. Only the complete menu of $s+n-1$ histories attains 10. For either construction the fit indicator used above adds exactly $r$ labels without changing the shared tables across architectures.
\end{IEEEproof}

The difference of one in \eqref{eq:pure} persists even though the systems face identical costs for every action. For $n>2$, attaining the larger difference in \eqref{eq:sizes} requires more than a loss of observational distinctions. The proof identifies the operative restriction. A common minimizing action and common informed cost in each world already suffice for the improved upper bounds at a maximizing menu.

\subsection{A useful class of stable joint fits}
For a shared parameter $x\in\R^d$ consider the objective
\begin{equation}
 R(x)+\sum_{j=1}^{a_0}\beta_j\max_{a\in M}\ell_{ja}(x),
 \qquad \beta_j>0 .
\end{equation}
Assume differentiable convex terms, a strongly convex objective for every nonempty menu and reconstruction of the relevant fitted tables from the optimizer, the attained maxima and the individual records. Then $r\le d+a_0$. At the unique optimizer $x_*$, stationarity gives nonnegative weights on active pairs satisfying
\[
 \sum_{j,a}\rho_{ja}\nabla\ell_{ja}(x_*)=-\nabla R(x_*),
 \qquad \sum_a\rho_{ja}=\beta_j.
\]
A vertex of this bounded feasible polytope has at most $d+a_0$ positive entries by linear dependence. Retain their labels. Each maximum is attained by a retained term and stationarity remains valid. Uniqueness preserves the fit. Any other records whose losses at $x_*$ do not exceed the respective maxima may also enter jointly, giving an interval for the deletion procedure. Such joint extension requires justification for each induction rule. For instance a fit recording whether two specified labels are both present need not be preserved by their union, even if either addition alone is harmless.

\section{Stability Under Averaging}\label{sec:mean}
Averaging distinguishes the two specifications further. Here $H(M)=\mu_M$ is the unweighted mean of source statistics in $\R^d$ of diameter $A$ in a fixed norm. Assume all nonempty subsets are legal, observation partitions are fixed, and individual costs including permanent actions are uniformly Lipschitz in $\mu_M$ with constants $\ell_P,\ell_Q$ for the two architectures. Write $D_k,J_k$ for the maxima over at most $k$ histories.

\begin{theorem}[Approximation and its limit]\label{thm:approx}
Set $h_0=s+n$ in general and $h_0=s+n-1$ under pure observation coarsening with $s\ge2$. For $h_0\le k\le m$,
\begin{equation}
 0\le D-D_k\le
 \frac{2(\ell_P+\ell_Q)A}{k}
 \left(h_0+\frac{d+1}{4}\right).\label{eq:rate}
\end{equation}
The order $1/k$ is sharp for fixed dimension and interface size. No bound tending uniformly to zero with $k$ holds for $J-J_k$ under these assumptions, even for pure observation coarsening with two worlds and smooth scalar costs.
\end{theorem}
\begin{IEEEproof}
If a maximizing library for $D$ has size at most $k$, then $D_k=D$. Otherwise let its size be $N>k$. Freeze all costs at the maximizing mean. Retain the $u\le h_0$ distinct decision and comparator histories from the proof of Theorem~\ref{thm:size} or~\ref{thm:pure}. At this fixed mean the fit requires no support. Every restriction that retains these histories has frozen comparison at least $D$.

We adapt the fixed-cardinality rounding argument of \cite[Sec.~2]{sums} to mandatory labels. Assign weight one to each mandatory point and $(k-u)/(N-u)$ to each remaining point. The resulting average with total weight $k$ differs from the original mean by at most $Au(N-k)/(kN)$, by writing both as mixtures of the two group means. For $u=0$ the averages coincide. Keep the optional weight sum and vector sum fixed and move to a vertex of this slice of the unit box. At most $d+1$ coordinates are fractional. If there are $l>0$ such coordinates their sum is an integer $j$. Round the largest $j$ up and the rest down. The mass moved is at most $j(1-j/l)\le l/4$ since the largest $j$ sum to at least $j^2/l$. Moving this mass costs at most $Al/4$ in norm before division by $k$. This gives an actual unweighted $k$-subset with mean change at most
\begin{equation}
 \rho_k=\frac{A}{k}\left(\frac{u(N-k)}{N}+\frac{d+1}{4}\right).
 \label{eq:drift}
\end{equation}
For each fixed cap, the informed minimum changes by at most $\ell_X\rho_k$. Taking its minimum with the cap cannot increase that error. The policy cost itself moves by at most the same amount. Finite min and max are nonexpansive in the uniform norm, so $T_X$ moves by at most $2\ell_X\rho_k$, uniformly in the cap. Equation~\eqref{eq:all} proves \eqref{eq:rate}.

For sharpness let $m-1$ labelled records have statistic zero and one have statistic one. Use the prediction $(b_a+\mu_M)/2$ from statistic $b_a$, squared error at targets $-1/2$ and 1, and a permanent action costing 10. One original plan reveals the world and one replacement plan is blind. The original attains the informed cost in each world, hence its selected pair dominates every other original pair. Both architectures have the same informed costs, so any replacement's excess in worst absolute loss is bounded by its regret. With only one type of source both gaps vanish. A mixed menu of size $k$ gives predictions $1/(2k)$ and $1/2+1/(2k)$. Direct subtraction gives worst regrets $3/4-1/(2k)$ and $3/4+1/(2k)$ respectively. Only the full menu attains the maximum, and for $m\ge2k$, $k\ge2$, the loss in restricting to $k$ records is at least $1/(4k)$.

To show the instability of $J$, take $m\ge2$ histories with distinct scalar statistics
\[
 -1,\qquad \frac{2i}{m(m-1)}\quad (1\le i\le m-1).
\]
Only the full menu has mean zero. Designate two histories $\alpha_1,\alpha_2$. On plan $A$, $P$ observes the world and $Q$ is blind. At world $w$ only $\alpha_w$ costs 1, and every other action costs 4. On a second plan $B$ both systems are blind and each history has cost vector
\[
 (0,\,2+\delta-\mu_M^2/2).
\]
The permanent action costs 4 in each world under either plan. First set $\delta=0$. When both designated records survive, the informed vector is $(0,1)$. The efficient choice on $A$ for $P$ gives $(1,1)$, whereas plan $B$ gives
\[
 (1-\mu_M^2/2,\,2-\mu_M^2/2)
\]
on both systems. The blind $Q$ cannot use $A$ without incurring 4. At mean zero $P$ selects $A$ by the loss tie-break, giving $J_M=1$. At any other mean $P$ selects $B$ on regret and $J_M=0$. If either designated label is absent, $B$ dominates every feasible use of $A$ for both systems. Thus $J-J_k=1$ for every $k<m$, with diameter at most two and Lipschitz constants at most one.

The separation also holds with a strict choice of plan on every menu. Take
\[
 0<\delta<\tfrac12\min_{\varnothing\ne M\subsetneq K}\mu_M^2.
\]
The full menu now favors $A$ strictly on regret, and every proper menu favors $B$. The gap $J-J_k$ is $1+\delta$ for $k<m$. The regret margin can shrink with $m$ even though the costs remain uniformly Lipschitz.
\end{IEEEproof}

At a fixed menu and cap, the optimal value is continuous in the fitted mean. The discontinuity for $\delta=0$ comes from selecting the reference. For full coverage, reject when $D_k>\epsilon$ and accept when $D_k$ plus the bound in \eqref{eq:rate} is at most $\epsilon$. Otherwise the reduced search is inconclusive.

\subsection{When a selected reference is stable}
At a maximizing menu for $J$ define the one-sided modulus
\[
 \beta(e)=\max_{\pi:\,R_P(\pi)\le V_P+e}
                  [L_P(\pi)-B_P]_+ .
\]
Let $N$ be the size of this maximizer. If $N\le k$ then $J=J_k$ and no approximation is needed. Otherwise assume $u\le k<N$ where $u$ counts distinct required histories. In rule 2 retain the labels from Theorem~\ref{thm:size} and form a subset using \eqref{eq:drift} with this $u$. At the frozen fit the retained original oracle labels keep every retained policy's regret unchanged. The selected original policy survives. After a mean shift of at most $\rho_k$, the new original minimizer therefore had old regret at most $V_P+4\ell_P\rho_k$. The new $B_P$ can rise by at most $\ell_P\rho_k+\beta(4\ell_P\rho_k)$. For each response the original blocking worlds still witness either a regret violation with retained comparator or a raw loss violation. Writing $L=\ell_P+\ell_Q$, we obtain
\begin{equation}
 J-J_k\le\max\{2L\rho_k,\ L\rho_k+\beta(4\ell_P\rho_k)\}.
\end{equation}
Indeed each retained regret witness loses at most $2\ell_Q\rho_k$ and the original regret threshold rises by at most $2\ell_P\rho_k$. A loss witness loses at most $\ell_Q\rho_k$ plus the stated rise in $B_P$. Under rule 1 the regret witnesses alone give $2L\rho_k$. A positive regret separation from all policies with higher absolute loss makes the modulus zero for sufficiently small shifts. This is a conditional bound at the maximizing fit. A usable advance certificate needs a known uniform separation or bound on the modulus.

\section{Verification and Interpretation}\label{sec:verify}
\subsection{Finite systems independent of the application}
We implemented the two interval tests and checked them against enumeration of whole policies. Each of 128 synthetic banks has four histories, one permanent action and three worlds. Its 15 nonempty menus are allocated to two fitted classes. Each class specifies three architectures with two plans apiece. We draw integer costs uniformly from 0 through 15 and observation codes from three symbols. The classes permit partitions and losses to change together. A separate algorithm constructs the attainable pairs by enumerating decoders, without using the cell formula.

Across 1920 menu comparisons, the selected pair and joint excess matched the direct calculation. We checked 6402 inclusions of a menu in a lower or upper certificate, counting the seed and repeated inclusions. All inequalities held. The search recovered the maximum and lowest maximizing mask within each class. The capped representation agreed with direct coverage of attainable sets, and the triangle inequality for full coverage held in every instance. A further check verified both sides of \eqref{eq:relax} on 15883 intervals containing a feasible menu across the 256 fitted classes. The full-coverage search matched the exhaustive maximum and mask in every class, using 1171 feasible seed evaluations plus the interval calculations.

Table~\ref{tab:finite} distinguishes the statements that can fail. These correlated menu checks describe the constructed systems. They do not estimate population incidence. We also checked the deterministic counterexamples. For $s=3,n=4,r=0$ in the selected construction of Theorem~\ref{thm:size} we checked every nonempty subset of ten records. The full set scored 10 and the best proper subset scored 9.

For Theorem~\ref{thm:pure} we enumerated every nonempty menu in both constructions for $2\le s\le n\le5$ and $r=0$, a total of 3700 menus. In each case the complete menu alone attained 10. The best proper menu scored 9 for the selected construction and 8 for the full construction. Decoder enumeration reproduced all nine entries of Table~\ref{tab:worked}. For Theorem~\ref{thm:approx}, exact rational calculations confirmed both versions of the instability example on every nonempty menu for $2\le m\le9$ (2024 cases).

\begin{table}[t]
\centering\footnotesize
\caption{Strict separations on 1920 finite menus}\label{tab:finite}
\begin{tabular}{lr}
\toprule
Comparison & Menus\\
\midrule
One policy requires more slack than separate policies & 91\\
Separate tests pass at zero but $J_M>0$ & 8\\
Full coverage requires more slack than $J_M$ & 52\\
Selected reference passes at zero but $D_M>0$ & 10\\
Triangle inequality fails for selected references & 20\\
\bottomrule
\end{tabular}
\end{table}

\subsection{What the certificate says about new worlds}
The policy chosen at a known menu is tied to its model worlds. To state the extrapolation issue precisely, fix both policies including their actions on previously unobserved codes. For each architecture let $u_X(w)$ be the pair consisting of the policy's regret in $w$ against its informed comparator and its raw cost there. Write $U_X(W)$ for the coordinatewise maximum. Suppose the replacement covers the selected original pair within $\epsilon$ on $W$. For another world set $W'$ define
\begin{align*}
 e_Q&=\max_i[U_Q(W')_i-U_Q(W)_i]_+,\\
 e_P&=\max_i[U_P(W)_i-U_P(W')_i]_+ .
\end{align*}
Then each component of $U_Q(W')-U_P(W')$ is at most $\epsilon+e_Q+e_P$ by addition and subtraction. One sufficient condition for small $e_Q$ is that every new world has a model world bounding both replacement scores within a small tolerance. For the original, coverage is needed in the opposite direction. Without such information the bound is diagnostic only. A single new world may give an indistinguishable code but arbitrarily high cost for the chosen response while another action remains cheap. Finite-menu exactness supplies no sampling guarantee.

\section{A Detector With Optional Transfer}\label{sec:plant}
Can a one-bit regime estimate replace a two-bit estimate after maintenance? Here the numerical signal enters the fit, so the substitution goes beyond pure observation coarsening. We use the line layout and recovery milestones of the manufacturing studies \cite{factory1,factory2}. The histories and targets are synthetic. The primary experiment examines refitting and tests policies designed on six target regimes against 48 additional draws from the same law. The two replacement specifications coincide in this experiment.

\subsection{From the signal to production loss}
Each source or target has angle $\tau$ uniform on $[-1.2,1.2]$ radians. Healthy measurements are independent Gaussian vectors with mean $-3.5(\cos\tau,\sin\tau)$ and identity covariance. Damage has mean zero and the same covariance. Estimate the angle from the negative sample mean and clip it to the stated range. Source statistics $b_a$ use 100 healthy windows and a .05-radian grid. The private fit is $u_a=(b_a+\mu_M)/2$ with $\mu_M$ the surviving mean. Controls replace $\mu_M$ by the midrange or the frozen full-bank mean, or use $u_a=b_a$.

A plan chooses offset $o=\pm.10$. Round the angle estimate from the first 100 healthy target windows to the nearest level in $(-.9,-.3,.3,.9)+o$. System $P$ transmits the level, and $Q$ transmits the midpoint of its lower or upper pair. The receiver uses $v_{100}=(z+u_a)/2$ on transfer and $v_{100}=z$ on decline. At $j=300,500$ it sets $v_j=[100v_{100}+(j-100)d_j]/j$, where $d_j$ uses samples 101 through $j$. An alarm above the standard normal .10 quantile along the fitted direction gives sensitivity .90 and false alarm probability
\[
 f_j=\Phi\big(\Phi^{-1}(.90)-3.5\cos(v_j-\tau)\big).
\]
We round rates to .001. The resulting discontinuous costs require the finite-table calculation here. We do not invoke the Lipschitz bound.

The five Bernoulli stations have baseline uptimes .92, .85, .95, .85 and .90. The four intervening buffers hold 2, 3, 3 and 2 parts, respectively. A false alarm rate $f$ multiplies the monitored uptime by $1-f$. Each cycle draws station availabilities independently. Service uses starting stock and allows a full buffer to receive a part if it releases one. With unlimited supply and discharge, we resolve service downstream first and enumerate all 32 availability patterns to propagate inventory probabilities and expected shipments over 144 states \cite{transient}.

The alarm-free stationary rate is .798885 units per cycle. For comparison, backward--forward aggregation on the same inputs \cite[Sec.~3.1.2]{aggregation} gives .806761 units per cycle or 1.152516 units per minute at an assumed .70 minutes per cycle. These round to the earlier values .8068 and 1.1525 \cite{factory2}. The agreement is numerical and does not identify the earlier solver. All losses below use full-state propagation.

Start in equilibrium at $f=.01$, use $.50$ until the first update and then apply the three fitted rates. Five minutes per window and cumulative rounding give stage lengths $l_j$ of 714, 1429, 1428 and 715 cycles through window 600. Carry the inventory distribution across updates. For expected stage shipments $S_j$, the loss in units of production is
\[
 \sum_j[1.12(.70)l_j-S_j]_+ ,
\]
rounded to .001. This measures shortfall of mean output in healthy operation. It assigns no cost to missed faults.

\subsection{Prospective simulation and refitting}
After a pilot we fixed an internal protocol for 64 new banks of seven histories, each with six model worlds. The five known station placements give 320 bank--station cases. Permitting at most two unavailable histories gives 29 menus per case. The primary test uses pooling and allows both systems and their informed benchmarks to decline transfer. It approves a case if $J\le5$ production units over approximately 50 hours. This allowance is illustrative. A secondary family includes all 127 nonempty menus.

At .001 resolution the selected-reference search matched exhaustive refitting on both the maximum $J$ and lowest maximizing mask in all $64\cdot5\cdot3\cdot2=1920$ comparisons. This count covers three induction rules and two availability families. In the primary condition it evaluated 8682 feasible seeds versus 9280 menus. On all nonempty libraries the corresponding counts were 38322 versus 40640 for pooling, 8960 versus 40640 for midrange and 2207 versus 40640 for independent fitting. These counts omit failed queries and preprocessing. Pooling can leave little scope for pruning.

\begin{table}[t]
\centering\footnotesize
\caption{Approvals in 320 cases with up to two histories offline. The final columns compare each rule to optional pooling.}\label{tab:line}
\setlength{\tabcolsep}{3.4pt}
\begin{tabular}{lrrr}
\toprule
Rule & Pass & Only this rule & Only pooling\\
\midrule
Optional pooling &280&--&--\\
Use the complete bank only &297&17&0\\
Freeze the pooled center &284&4&0\\
Independent &280&6&6\\
Midrange &280&0&0\\
Always decline &268&0&12\\
Compulsory pooling &97&0&183\\
\bottomrule
\end{tabular}
\end{table}

The decision can turn on a change in an individual prediction. At station 4 in bank 1018, withdrawing labels 0 and 4 leaves $\{1,2,3,5,6\}$. The pooled center moves from .42143 to .16 radians and the fit for label 2 from .68571 to .555. Under either fit, $Q$ chooses offset $-.10$, declines on the lower code and selects label 2 on the upper code. At transmitted value .5 in model world 0, the first post-update false alarm rate rises from .035 to .045 and stage throughput falls from 1.11741 to 1.10960 units per minute. With the center frozen the largest excess is 2.589. Refitting gives 10.402 and reverses approval. Table~\ref{tab:line} shows four such decision changes between frozen and refitted pooling.

In all 9280 primary menus the selected original policy declines transfer in every model world. It attains zero regret and the unavoidable first-stage loss $c$ for that placement. Since $m_Q(w)\ge c$, every replacement policy has $R_Q\le L_Q-c$. Thus
\[
 J_M=D_M=\min_\gamma L_Q(\gamma)-c .
\]
This explains why testing the two limits separately gives the joint decision here. Regret alone changes 12 numerical maxima but no approval at five units.

\emph{Exploratory comparison of tradeoffs.} A control that removes decline from both policies and both benchmarks does distinguish the specifications. In bank 1053 at station 4 with labels 0 through 4, the efficient pairs for $P$ are $(38.460,333.998)$ and $(51.934,319.140)$. The only efficient pair for $Q$ is $(0,361.785)$. Covering the first point requires 27.787 units and the second 42.645. These are also $J$ and $D$ over the 29 menus. Both exceed five. We selected this case after inspecting the control.

\begin{figure}[t]
\centering\includegraphics[width=\columnwidth]{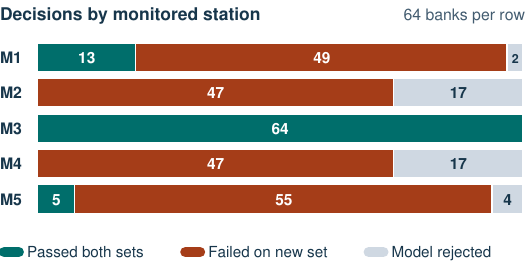}
\caption{Frozen policies on 48 new targets per bank. A model-approved case fails if either allowance is exceeded on at least one menu. The same 64 banks appear at all five stations.}
\label{fig:validation}
\end{figure}

\subsection{Frozen policies on new targets}
We saved and hashed all 9280 primary policy pairs before generating 48 new targets per bank from the same law. Each system uses the lowest feasible plan index, declines whenever feasible within its optimal bounds and otherwise takes the lowest feasible label. Unseen codes default to decline. We froze the policies, recomputed informed costs and compared the two systems' worst regrets and worst losses on the new set, then maximized the excesses over menus.

The model approved 280 of 320 cases, or 87.5\% (descriptive 95\% interval 81.9--92.5\%). Of those, 198 exceeded a limit on the new targets, or 70.7\% (66.9--74.0\%). The same cases exceeded both limits. Testing only the worst model menu identified 194. Intervals use percentiles of 5000 resamples of whole banks, preserving the repeated placements in Fig.~\ref{fig:validation}. There were 3072 fresh target draws.

Across approved cases, menus and new targets, $P$ always declined and $Q$ declined in 87.5\% of decisions. Mean loss rose from 238.795 to 241.576 units and mean regret from zero to 2.761. Always declining at the replacement's chosen offset gave 239.978 units. These averages give no evidence that optional transfer improved mean production loss over declining at the same offset. Rounding rates to .01 instead of .001 changed ten model decisions.

\subsection{Exploratory analysis of the same targets}
Of the 198 failures, 195 occurred even with the complete bank and 193 occurred on all 29 menus. In 113 failed cases $Q$ declined transfer on every menu and every new target. Thus the frozen-policy failures can occur without withdrawals or active transfer.

We next asked whether \emph{any} one-bit response could meet the limits on the 48 new targets alone. The fixed $P$ still attained $(0,c)$ there. For each menu we tried both offsets and every eligible pair of one-bit actions, including decline. In 181 of the 280 approvals at least one menu admitted no feasible response. In the other 17 frozen failures a redesign met both limits on this set. The same targets served to select and score those redesigns, so this is a feasibility calculation with no independent validation.

The size of the evaluation set also matters. For each approved case let $v$ count targets on which the frozen $Q$ exceeds $c+5$ on at least one menu. Since the raw bound controls both criteria here, a uniform subset of $k$ of the 48 targets fails with probability
\[
 1-\binom{48-v}{k}\big/\binom{48}{k}.
\]
Averaging over approved cases gives 11.2\% at one target, 39.6\% at six and 70.7\% at 48. These are conditional summaries of the same observations. The last percentage measures failures of a multi-target test and cannot be interpreted as a per-target risk.

\section{Discussion and Conclusion}
A history can matter to a replacement decision in three ways. It can help fit other histories, supply a feasible action or establish the cost against which a decision is judged. A policy that never selects a given history can still depend on it through the first or third role. Testing only the sources that a deployed decoder uses misses both dependencies.

\subsection{What the interface changes}
Theorems~\ref{thm:size} and~\ref{thm:pure} separate two effects of changing an upstream learner. Even if a signal only selects an action, retaining a selected point can require one more history in the worst case than retaining all tradeoffs. An original benchmark can matter in a world where raw loss already blocks the replacement. When the numerical signal also enters induction, the original and replacement benchmarks may require different records in the same world. The difference between the sharp bounds can then grow to $n-1$. For $n>2$ this larger separation is impossible under pure observation coarsening.

The extremal examples allow the number of plans to grow with the number of worlds and let the fit detect designated labels. Restricting either may reduce the counts. A small witness does not imply a fast search. Even before counting unsuccessful queries, the primary pooled search evaluated 8682 of 9280 menus.

\subsection{Choosing a replacement specification}
If priorities are fixed, preserving the selected point can suffice. In Section~\ref{sec:worked} this admits a coarser signal even though the operator loses the option to cut worst loss by 13 units. Full coverage prices that lost option. It also supports successive substitutions with additive allowances in common contexts and a controlled approximation under averaging. The failure of a uniform approximation for the selected reference persists under pure coarsening and strict plan preferences when the regret margin can approach zero.

All guarantees condition on the specified worlds, menus and deterministic decision structure. Shared constraints across cells, randomized decisions and feedback that changes the world set require separate analysis. The production study used an internal prospective protocol with synthetic data and no field validation. It shows how a refit can reverse an individual approval and how a larger set of target regimes can invalidate a frozen policy. An engineering assurance argument must justify the target coverage and the admissible responses as well as the source libraries.

\section*{Acknowledgment}
Large language models assisted in developing the material presented in this paper.

\appendix[Deletion Within a Fixed-Table Interval]\label{app:deletion}
Consider the basic test of Theorem~\ref{thm:completion} with the original policy, thresholds and replacement cells fixed. Suppose every nonempty menu in an interval is legal and shares fitted tables. At $\lambda=b-t$ define

\begin{equation}
 K_q(a,d)=\max_{w\in Z_q}\big[G_{qwa}-\min\{g_w(d),\lambda\}\big].
\end{equation}

Let $u_d=0$ on currently retained actions and $-\infty$ elsewhere. The max-plus product
\[
 (K_q\otimes u)_a=\max_d(K_q(a,d)+u_d)
\]
gives the exact capped cost of $a$ on $Z_q$. Indeed, interchanging the maxima over $w$ and $d$ takes the smallest available $g_w(d)$ separately in each world.

Start with the allowed actions passing $A_\pi(a)\le t$. Delete $a$ whenever the product falls below $t+j$ for some $q$ and update $u$. A qualifying subset protects its members at every step because additional comparators can only increase the product. Conversely, at termination the retained set qualifies if it is legal and contains all required and permanent actions. Choose the informed replacement minimizer at each strict world to recover the explicit certificate. For rule 2 also impose \eqref{eq:protect} and retain its labels. Independent fitting with unrestricted nonempty libraries gives one such interval. When a fit depends on joint membership, this operation alone cannot verify that the surviving set induces the proposed tables.

\ifdefined\XeTeXversion
  \IEEEtriggeratref{39}
\fi

\end{document}